\documentclass[11pt]{style/prism-princeton}

\usepackage{wrapfig}
\usepackage{subcaption}

\makeatletter
\newcommand{\longdash}[1][2em]{%
  \makebox[#1]{$\m@th\smash-\mkern-7mu\cleaders\hbox{$\mkern-2mu\smash-\mkern-2mu$}\hfill\mkern-7mu\smash-$}}
\makeatother
\newcommand{\omitskip}{\kern-\arraycolsep}

\newcommand{\ours}{MixWorld}
\newcommand{\mypara}[1]{\vspace{4pt}\noindent\textbf{#1}}

\author[1,2]{Lei Huang}
\author[1]{Abhay Deshpande}
\author[1]{Samuel M. Bateman}
\author[1]{Edison Zhu}
\author[3]{\mbox{Muhammad Zubair Irshad}}
\author[3]{Sergey Zakharov}
\author[2]{Zhengbo Zou}
\author[1]{Dhruv Shah}

\affiliation[1]{Princeton University}
\affiliation[2]{Columbia University}
\affiliation[3]{Toyota Research Institute}

\begin{document}

\title{MixWorld: Sim-and-Real Co-Training for Robotic World Models}

\abstract{
    Action-conditioned world models require training data spanning diverse interactions and camera viewpoints to generalize reliably, yet collecting such data at scale in the real world is challenging. Physics simulators offer a scalable alternative that can generate off-nominal interactions, such as retries and inter-object contacts, across diverse camera viewpoints. In this paper, we investigate whether large-scale simulation data can complement limited real-world data for training robotic world models. We present \textbf{\textcolor{princeton_orange}{\ours{}}}, a family of world models jointly trained on real-world and simulated robot trajectories, where real-world data ground predictions in the deployment domain while simulation data expand coverage of off-nominal interactions and camera viewpoints. Across three real-world datasets, \ours{} improves video prediction quality, achieves higher overall WorldArena scores, and receives higher human preference scores than Ctrl-World. The most pronounced gains in human preference occur on the evaluation set featuring missed grasps, inter-object contacts, and randomized camera viewpoints. Compared with the base world model, \ours{} increases Spearman correlation in policy evaluation from 0.196 to 0.475 and increases average success rates under Best-of-N test-time search by 16.7 percentage points across four tasks.
}


\website{https://mixworldmodel.github.io/}{mixworldmodel.github.io}


\def\codelist{\vspace*{0.7cm}}

\maketitle


\section{Introduction}
\label{sec:intro}




Recent advances in generative models~\cite{Rombach2022, Blattmann2023} built on diffusion~\cite{Ho2020, Song2021} and flow matching~\cite{Lipman2023} have substantially improved the visual fidelity of action-conditioned world models~\cite{Guo2026, Jain2026}, which predict future observations given robot actions. These models enable scalable policy evaluation~\cite{gr2025evaluating, Tseng2026, Quevedo2026}, test-time search~\cite{Zhu2025, assran2025v, Qi2026}, and synthetic data generation for policy improvement~\cite{Yang2024, chandra2025diwa, jiang2026world4rl}. These applications require accurate predictions even when robot actions deviate from successful trajectories, such as when a robot misses a grasp, disturbs neighboring objects, or retries a failed attempt. Without sufficient coverage of such transitions during training, world models may predict biased outcomes regardless of the actions taken. However, existing large-scale real-world robot datasets~\cite{Khazatsky2024, O’Neill2024} predominantly contain successful demonstrations, providing limited supervision for world models to learn off-nominal interaction dynamics.

\begin{figure*}[t]
    \centering
    \includegraphics[width=\textwidth]{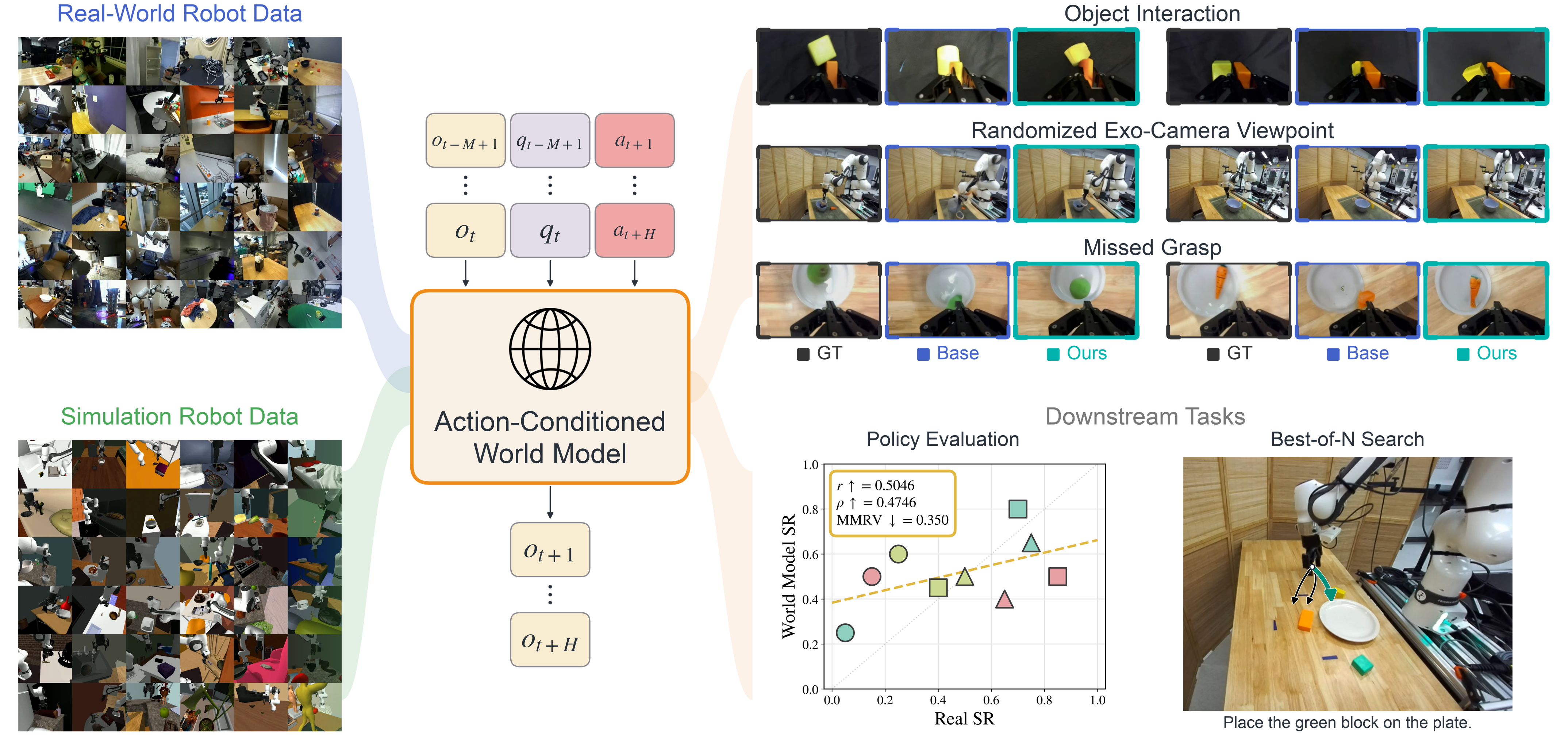}
    \caption{\textbf{Sim-and-real co-training improves action-conditioned world models for robotic manipulation.} \ours{} is jointly trained on 95k real-world and 550k simulated robot trajectories. Compared with Ctrl-World, our model more faithfully predicts object interactions and missed grasps across diverse camera viewpoints. These improvements translate into more accurate policy evaluation and higher manipulation success rates in Best-of-N search.}
    \label{fig:teaser}
\end{figure*}

To improve the fidelity of action-conditioned world models, recent works collect interactions beyond successful human demonstrations through autonomous robot policy rollouts~\cite{Yin2026a, Guo2026b}. To actively seek interactions that reveal how actions affect outcomes, AIM~\cite{bateman2026aim} learns a data collection policy that maximizes the mutual information between actions and next states conditioned on the current state. Although these approaches diversify training data, collecting interactions on physical robots~\cite{Yin2026a, Guo2026b} remains costly and difficult to scale. Simulation offers a complementary source of interaction experience that can be scaled without these constraints. Large-scale manipulation datasets can be efficiently generated in procedurally constructed environments~\cite{Raistrick2024, Kim2026}, providing broad coverage of interaction dynamics across diverse actions, objects, and environments. In robot manipulation, co-training policies on simulation and real-world data has been shown to outperform training on real-world data alone~\cite{Maddukuri25RSS, Wei2025a, lei2026mechanistic}. Yet, it remains unclear whether the benefits of sim-and-real co-training apply to action-conditioned world models and the interaction dynamics learned from large-scale simulation can transfer to the real world.

Transferring simulation experience to world models poses a particular challenge: predictions must capture both the physical consequences of robot actions and the visual appearance of real-world scenes. Our key insight is that visually distinct environments can nevertheless exhibit similar physical interaction dynamics, motivating the use of simulated and real-world data as complementary sources during training. Simulation provides broad coverage of off-nominal interactions and camera viewpoints, while real-world data grounds predictions in the appearance and dynamics of the deployment environment. We hypothesize that co-training on both sources improves generalization to scenarios underrepresented in real-world demonstrations.

To investigate this hypothesis, we develop \textbf{\textcolor{princeton_orange}{\ours{}}}, a family of action-conditioned world models jointly trained on 95k real-world and 550k simulated robot trajectories. We study two simple co-training strategies: na\"{\i}ve data mixing and low-rank adaptation (LoRA). Across three real-world evaluation datasets, sim-and-real co-training improves prediction quality, with particularly pronounced gains on off-nominal interactions and unfamiliar camera viewpoints. These improvements also translate to downstream tasks. Compared with Ctrl-World~\cite{Guo2026}, \ours{} increases Spearman's rank correlation for policy evaluation from 0.196 to 0.475 and improves task success rates in Best-of-N test-time search by 16.7 percentage points.
\section{Related Work}
\label{sec:related_work}

World models learn to predict the dynamics of the environment conditioned on an agent's actions~\cite{Ha2018, Hafner2025}. In robotic manipulation, action-conditioned video prediction has been widely studied as a means of learning visual dynamics directly from robot interaction data~\cite{Finn2016, Finn2017, Ebert2018}. Recent works~\cite{Guo2026, Jain2026} train video world models on large-scale robot datasets~\cite{Khazatsky2024, walke2023bridgedata} to support downstream tasks such as policy evaluation and improvement. However, the predominance of successful demonstrations in these datasets limits the coverage of state-action transitions. To address this limitation, PlayWorld~\cite{Yin2026a} and VLAW~\cite{Guo2026b} collect additional real-world robot data through autonomous policy rollouts to fine-tune world models. We instead leverage large-scale simulation data to broaden coverage of off-nominal interactions and camera viewpoints.

Simulation has supported automated generation of large-scale robot manipulation datasets~\cite{mandlekar2023mimicgen, wang2024robogen}. Policies trained exclusively on simulation data have demonstrated zero-shot transfer to real-world manipulation tasks~\cite{Deng2025GraspVLA, Deshpande2026, Tian2026InternData}. An alternative line of work jointly trains policies on simulation and real-world demonstration data~\cite{Bousmalis2018, Nasiriany2024robocasa}. Notably, simply mixing simulated and real-world demonstrations during training can improve policy performance over training on real-world data alone~\cite{Maddukuri25RSS, Wei2025a, lei2026mechanistic}. While these studies focus on learning policies from simulated and real-world demonstrations, our work examines the transfer of action-conditioned dynamics across two domains.

While training policies with imitation learning typically relies on expert demonstrations, training action-conditioned world models requires broader coverage of state-action transitions, including those resulting in task failures or unsafe outcomes~\cite{pitis2020counterfactual, Hansen2026Hallucination}. Collecting such interactions at scale in the real world can be costly and hazardous, making simulation a natural source of complementary training data. Evidence for this approach has emerged in autonomous driving, where augmenting real-world driving demonstrations with simulated non-expert trajectories improves world model controllability under hazardous driving scenarios~\cite{Yang2025}. A related approach in world models for robotic manipulation uses simulation to generate diverse interactions for world model pretraining~\cite{Levy2026}. Specifically, they combine expert and suboptimal policies with action perturbations to generate diverse simulated trajectories for pretraining latent world models. These models subsequently adapt to real-world dynamics through online interactions while retaining the learned representations, reward and value functions. In contrast, we investigate whether jointly training action-conditioned video world models on simulated and real-world robot trajectories improves visual dynamics prediction across diverse interactions and camera viewpoints without task-specific online adaptation.

\section{Problem Formulation}
\label{sec:problem_formulation}

We study whether co-training on simulation and real-world robot data improves the world model's prediction of real-world manipulation dynamics. Let $\mathcal{D}_{\mathrm{real}}$ and $\mathcal{D}_{\mathrm{sim}}$ denote the real-world and simulated robot trajectory datasets, respectively. At time $t$, the multi-view visual observation is $o_t=(I_t^{(1)},\ldots,I_t^{(K)})$, where $I_t^{(k)}$ denotes the RGB image from camera $k$. The proprioceptive state $q_t$ consists of the end-effector Cartesian position, orientation, and gripper position. We define the observation history as $\mathcal{H}_t=((o_{\tau_1},q_{\tau_1}),\ldots,(o_{\tau_M},q_{\tau_M}))$, where $\tau_1<\cdots<\tau_M=t$ are the selected frame indices. Following Ctrl-World~\cite{Guo2026}, each action $a_{t+k}$ shares the same representation as $q_t$ and specifies the end-effector pose and gripper position at time $t+k$. Given a prediction horizon $H$, we learn the conditional distribution
\begin{equation}
    p_{\theta}\!\left(
        o_{t+1:t+H}
        \mid \mathcal{H}_t,a_{t+1:t+H},\ell
    \right),
    \label{eq:world_model}
\end{equation}
where $o_{t+1:t+H}=(o_{t+1},\ldots,o_{t+H})$ denotes the sequence of future multi-view observations, $\ell$ is an optional language instruction, and $\theta$ denotes the model parameters.

Given the two datasets, we formulate sim-and-real co-training as minimizing a weighted combination of the training losses over both domains. Let $\mathcal{L}(\theta;\mathcal{D})$ denote the expected training loss over samples from dataset $\mathcal{D}$. We optimize
\begin{equation}
    \mathcal{L}_{\mathrm{total}}
    =
    \alpha\,\mathcal{L}\left(\theta;\mathcal{D}_{\mathrm{sim}}\right) + \left(1-\alpha\right)\,\mathcal{L}\left(\theta;\mathcal{D}_{\mathrm{real}}\right),
    \label{eq:co_training}
\end{equation}
where $\alpha\in[0,1]$ controls the proportion of simulated data during training. Following prior work on sim-and-real policy co-training~\cite{Maddukuri25RSS}, we sample each training example from $\mathcal{D}_{\mathrm{sim}}$ with probability $\alpha$ and from $\mathcal{D}_{\mathrm{real}}$ otherwise.

We evaluate the learned world model on real-world robot trajectories, with particular emphasis on predicting off-nominal interactions and generalizing to camera viewpoints underrepresented in $\mathcal{D}_{\mathrm{real}}$.

\section{Sim-and-Real Co-Training for Action-Conditioned World Models}
\label{sec:method}

We first describe the real-world and simulation robot datasets, followed by the architecture of our action-conditioned world model and the two co-training strategies.

\subsection{Heterogeneous Dataset}

\mypara{Real-World Data.}
We source our real-world robot data from the DROID dataset~\cite{Khazatsky2024}, which contains human-teleoperated demonstrations collected using a standardized robot setup in everyday environments. It contains 95k trajectories including 76k successful episodes and 19k unsuccessful episodes, totaling 350 hours and spanning 564 scenes across 52 buildings. Each episode provides three synchronized camera views, including two external cameras and a wrist camera, alongside robot proprioception and language annotations. These varied collection settings capture diverse real-world appearances and physical interaction dynamics. Before sim-and-real co-training, we pretrain the action-conditioned world model on the DROID dataset.

\mypara{Simulation Data.}
For large-scale diverse simulation data, we turn to MolmoBot-Data~\cite{Deshpande2026}, specifically the Franka Pick-and-Place subset which targets the DROID platform. MolmoBot-Data is generated via large-scale procedural generation in MolmoSpaces~\cite{Kim2026}. MolmoBot-Engine generates this data by sampling from a large set of multi-room environments, sampling manipulation tasks with those environments, and rolling out a scripted demonstrator while rejection filtering to ensure specific criteria are met. By implementing sophisticated action disturbances and aggressive randomization as well as recovery and retry behavior, MolmoBot-Engine produces diverse interaction behavior ideal for large-scale training. In total, we use 2,638 hours of simulation data, spanning 550k episodes across over 60k environments and 7k assets.


\subsection{Action-Conditioned World Model} 

\begin{figure*}[t]
    \centering
    \includegraphics[width=\textwidth]{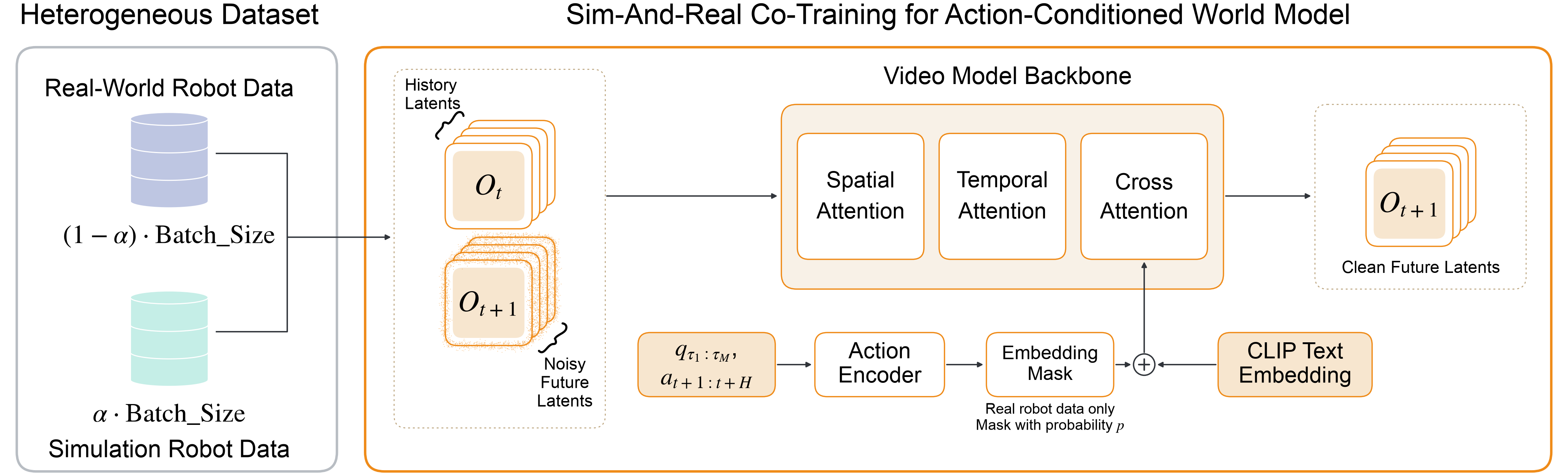}
    \caption{Architecture of action-conditioned world model.}
    \label{fig:method}
\end{figure*}

\mypara{World Model Architecture.}
Following Ctrl-World~\cite{Guo2026}, \ours{} adopts a Stable Video Diffusion (SVD) backbone~\cite{Blattmann2023} to jointly predict future multi-view observations conditioned on visual and proprioceptive history and robot actions (Fig.~\ref{fig:method}). A frozen variational autoencoder (VAE) independently encodes each camera view, and the resulting latents are concatenated along the height dimension. A spatiotemporal U-Net jointly denoises the multi-view latents conditioned on historical observations and the current image anchor. An MLP projects historical proprioceptive states and future actions into frame-level embeddings, which condition the corresponding visual tokens through cross-attention. When available, a language instruction embedding from a frozen CLIP text encoder~\cite{radford2021clip} is added to each frame-level embedding.

\mypara{Diffusion Training Loss.}
Let $Z=(Z_0,\ldots,Z_H)$ denote the clean multi-view latents, where $Z_i$ corresponds to observation $o_{t+i}$. During training, we perturb $Z$ with Gaussian noise as $Z_\sigma=Z+\sigma E$, where $E\sim\mathcal{N}(0,I)$ and $\log\sigma\sim\mathcal{N}(0.7,1.6^2)$. We train the model using an EDM-style noise-weighted reconstruction objective~\cite{karras2022elucidating}:
\begin{equation}
    \mathcal{L}_{\mathrm{diff}}
    =
    \mathbb{E}_{Z,c,\sigma,E}\!\left[
        \frac{1+\sigma^2}{\sigma^2}
        \left\|
            \hat{Z}_{\theta}(Z_\sigma,\sigma,c)-Z
        \right\|_2^2
    \right],
    \label{eq:diffusion_loss}
\end{equation}
where $c$ denotes the visual, proprioceptive, action, and language conditioning, and $\hat{Z}_{\theta}$ denotes the denoised latents. Training samples are drawn from the heterogeneous dataset as defined in Eq.~\eqref{eq:co_training}.

\mypara{Latent Dynamics Consistency Loss.} 
While the diffusion objective penalizes reconstruction errors at individual frames, it does not explicitly supervise temporal changes in latent representations. Inspired by latent overshooting~\cite{hafner2019learning} and temporal consistency objectives in driving world models~\cite{Yang2025}, we introduce an auxiliary loss that matches temporal differences between reconstructed and ground-truth latents over multiple time intervals. Let $\Delta_j Z_i=Z_{i+j}-Z_i$ denote the temporal difference over an interval of $j$ frames. We define the latent dynamics consistency loss (DCL) as
\begin{equation}
    \mathcal{L}_{\mathrm{dyn}}
    =
    \mathbb{E}_{Z,c,\sigma,E}\!\left[
        \frac{1}{J}
        \sum_{j=1}^{J}
        \frac{1}{H+1-j}
        \sum_{i=0}^{H-j}
        \|\Delta_j\hat{Z}_i-\Delta_j Z_i\|_2^2
    \right],
    \label{eq:dynamics_consistency}
\end{equation}
where $\hat{Z}_i$ denotes the reconstructed latent at time $t+i$, and $J\leq H$ specifies the maximum temporal interval.

\mypara{Overall Training Objective.}
Combining diffusion loss and DCL, we obtain
\begin{equation}
    \mathcal{L}_{\mathrm{total}} = \mathcal{L}_{\mathrm{diff}} + \lambda_{\mathrm{dyn}}\mathcal{L}_{\mathrm{dyn}},
    \label{eq:training_obj}
\end{equation}
where $\lambda_{\mathrm{dyn}}$ controls the strength of temporal supervision.

\subsection{Sim-and-Real Co-Training}
Starting from a world model pretrained on real-world demonstrations from DROID~\cite{Khazatsky2024}, we investigate two strategies for incorporating simulation data while preserving the model's ability to predict real-world visual dynamics: full-parameter fine-tuning and low-rank adaptation.

\mypara{Full-Parameter Fine-Tuning.} 
Prior work on robotic manipulation has shown that simply mixing simulated and real-world demonstrations can substantially improve policy performance in the real world without domain-specific architectural modifications~\cite{Maddukuri25RSS, Wei2025a, lei2026mechanistic}. Motivated by these findings, we adopt the same data mixing strategy for training world models. Specifically, we jointly update all parameters of the pretrained U-Net and action encoder using the mixture defined in Eq.~\eqref{eq:co_training}. Both domains share the same noise schedule and denoising objective, with $\lambda_{\mathrm{dyn}}=0$. We refer to this strategy as \emph{Na\"ive Mix} in the experiments and results.

\mypara{LoRA Fine-Tuning.} 
While full-parameter fine-tuning provides flexibility for learning from simulated interactions, the visual discrepancy between simulated and real-world observations may compromise the visual fidelity of a world model pretrained on real-world data. We hypothesize that adapting the attention layers of the denoiser can capture additional interaction dynamics while preserving much of the visual knowledge acquired during pretraining. Specifically, spatial and temporal attention model dependencies across spatial locations and video frames, while cross-attention incorporates action information into visual predictions. We therefore restrict denoiser updates to attention projections through LoRA~\cite{hu2022lora}.

We freeze the pretrained U-Net and introduce trainable low-rank updates to the query, key, value, and output projections of its attention layers. For each pretrained projection $W\in\mathbb{R}^{d_{\mathrm{out}}\times d_{\mathrm{in}}}$, the adapted weight is
\begin{equation}
    \tilde{W} = W + \frac{\alpha_{\mathrm{LoRA}}}{r}BA,
\end{equation}
where $A\in\mathbb{R}^{r\times d_{\mathrm{in}}}$ and $B\in\mathbb{R}^{d_{\mathrm{out}}\times r}$ are trainable matrices, $r$ is the adaptation rank, and $\alpha_{\mathrm{LoRA}}$ is a scaling factor. We initialize $B$ to zero so that the adapted denoiser initially matches the pretrained denoiser. During co-training, we jointly optimize the low-rank matrices and the action encoder using the combined training objective (Eq.~\ref{eq:training_obj}).

Inspired by conditioning dropout in classifier-free guidance~\cite{ho2022classifier}, we adopt domain-asymmetric action dropout~\cite{Yang2025} to encourage the model to retain a real-world visual prior while learning action-conditioned dynamics from both domains. Specifically, we mask action embeddings with probability $0.5$ for real-world trajectories and retain them for all simulated trajectories. Consequently, the model learns to predict future observations without action conditioning exclusively from real-world trajectories, while action-conditioned prediction is supervised by both domains.

\section{Experiments}
\label{sec:experiments}

We evaluate the prediction quality of \ours{} and its utility for downstream robotic manipulation tasks. Our experiments address three research questions:
\textbf{Q1:} Does sim-and-real co-training improve video prediction quality, particularly for off-nominal interactions and unfamiliar camera viewpoints?
\textbf{Q2:} Does sim-and-real co-training improve agreement between world model and real-world policy evaluations?
\textbf{Q3:} Can test-time search with \ours{} improve manipulation success rates over the base policy and search with Ctrl-World?

\subsection{Experimental Setup}

\mypara{Hardware Setup.}
Following the DROID platform~\cite{Khazatsky2024}, we use a Franka Research 3 arm equipped with a Robotiq 2F-85 gripper, two ZED 2i exocentric cameras, and a ZED Mini wrist camera.

\mypara{Implementation Details.}
We initialize both variants of \ours{} from the official Ctrl-World checkpoint pretrained on DROID~\cite{Guo2026}. The model comprises a 1.3B-parameter SVD U-Net and a 2.1M-parameter action encoder. We co-train on DROID and MolmoBot-Data for 100k steps with a batch size of 128 and an image resolution of $320\times192$, using eight NVIDIA H200 GPUs for 2--3 days.

For Na\"ive Mix, we use a simulation mixing ratio of $\alpha=0.9$ and a learning rate of $10^{-5}$. For LoRA with DCL, we use $\alpha=0.5$ and rank-64 adapters, with learning rates of $10^{-4}$ for the adapters and $10^{-5}$ for the action encoder. This configuration updates 28.7M parameters and uses $\lambda_{\mathrm{dyn}}=0.1$ and $J=4$ for DCL.

\mypara{Baselines and Checkpoint Selection.}
We compare against the official checkpoints of Ctrl-World~\cite{Guo2026} and WEAVER~\cite{Jain2026}. We select checkpoints based on the number of improvements over pretrained Ctrl-World across 30 combinations of three evaluation datasets, two camera views, and five video prediction metrics. This criterion favors consistent improvements across evaluation settings without directly aggregating metrics of different scales. Unless otherwise specified, we report results for Na\"ive Mix at 65k steps and LoRA with DCL at 70k steps. All downstream experiments use the Na\"ive Mix checkpoint at 65k steps as our method.

\subsection{Video Prediction Quality}

\mypara{Evaluation Datasets.} 
To mitigate potential bias associated with any single evaluation dataset, we evaluate video prediction quality on trajectories drawn from three independently sourced evaluation sets: Ctrl-World~\cite{Guo2026}, WEAVER~\cite{Jain2026}, and an additional set of trajectories collected by us. Ctrl-World contributes 30 trajectories spanning 5 tasks: \emph{Drawer}, \emph{PnP}, \emph{Wipe Table}, \emph{Laptop}, and \emph{Fold Towel}. WEAVER contributes 100 trajectories across 5 tasks, with 20 trajectories per task: \emph{Stack Bowls}, \emph{PnP Bag}, \emph{PnP Marker}, \emph{PnP Towel}, and \emph{Pour Beans}. To evaluate generalization to off-nominal interactions and unfamiliar camera viewpoints, we additionally collect 60 \emph{PnP} trajectories via teleoperation on the DROID platform. These trajectories cover three conditions underrepresented in the other two datasets, with 20 trajectories each: \emph{successful manipulation under randomized exocentric camera viewpoints}, \emph{missed grasps}, and \emph{inter-object interactions}. We generate a total of 1,920 clips from the three datasets for trajectory replay prediction and evaluation.

\mypara{Evaluation Metrics.} 
We evaluate video prediction quality using frame-level metrics (PSNR~\cite{Hore2010psnr}, SSIM~\cite{Wang2004ssim}, and LPIPS~\cite{zhang2018lpips}), an image-distribution metric (FID~\cite{heusel2017fid}), and a video-distribution metric (FVD~\cite{unterthiner2018fvd}). We further evaluate the predicted videos using WorldArena~\cite{Shang2026worldarena}, a unified benchmark for embodied world models. Since quantitative metrics may not align effectively with human preference, we additionally perform Arena-style A/B human preference comparison evaluation~\cite{chiang2024lmarena} with 5 unique annotators and 510 comparisons, reporting an Arena style human preference ELO score using Bradley Terry preference model~\cite{Bradley1952bradleyterrypreference}.

\mypara{Visual Fidelity.}
Table~\ref{tab:metric_multi_eval_data} shows that sim-and-real co-training improves video prediction quality across evaluation datasets and camera views. LoRA with DCL outperforms Ctrl-World on all five metrics across all three evaluation sets and both camera views, achieving the strongest overall performance on the Ctrl-World and WEAVER evaluation sets. On our evaluation set, Na\"ive Mix achieves the best PSNR, SSIM, and LPIPS in both exocentric and wrist views. Video-level improvements are particularly pronounced in exocentric views, where Na\"ive Mix reduces FVD by 43.7\% relative to Ctrl-World on our evaluation set. However, these gains are less consistent in wrist views, where Na\"ive Mix slightly increases FVD on our evaluation set relative to Ctrl-World.

\mypara{WorldArena Evaluation.}
Table~\ref{tab:worldarena_overall} shows that both co-training strategies improve the overall EWMScore from 60.76 for Ctrl-World to 63.41 for Na\"ive Mix and 63.13 for LoRA with DCL. The largest gains occur in trajectory accuracy, with relative improvements of 13.0\% and 9.6\%, respectively. Both variants also improve subject and background consistency by over 8\%, while LoRA with DCL achieves the highest JEPA similarity of 89.0 (+6.7\%). Improved interaction quality further suggests that co-training benefits robot-object interaction prediction beyond visual fidelity. 

\begin{table*}[t]
  \centering
  \caption{World model prediction quality comparison across different out-of-distribution (OOD) datasets. Results are evaluated on exocentric and wrist views. Best scores are shown in \textbf{bold} and second-best results are \underline{underlined}. WEAVER shows wrist view only because it predicts an exocentric view and a wrist camera view.}
  \label{tab:metric_multi_eval_data}

  \resizebox{\textwidth}{!}{%
  \begin{tabular}{@{}ll ccccc|ccccc|ccccc@{}}
  \toprule
  \multirow{2}{*}{\textbf{View}}
  & \multirow{2}{*}{\textbf{Model}}
  & \multicolumn{5}{c|}{\textbf{Eval Set 1}~\cite{Guo2026}} 
  & \multicolumn{5}{c|}{\textbf{Eval Set 2}~\cite{Jain2026}} 
  & \multicolumn{5}{c}{\textbf{Our Eval Set}} \\
  \cmidrule(lr){3-7}
  \cmidrule(lr){8-12}
  \cmidrule(lr){13-17}
  &
  & PSNR $\uparrow$ & SSIM $\uparrow$ & LPIPS $\downarrow$ & FID $\downarrow$ & FVD $\downarrow$
  & PSNR $\uparrow$ & SSIM $\uparrow$ & LPIPS $\downarrow$ & FID $\downarrow$ & FVD $\downarrow$
  & PSNR $\uparrow$ & SSIM $\uparrow$ & LPIPS $\downarrow$ & FID $\downarrow$ & FVD $\downarrow$ \\
  \midrule

  \multirow{4}{*}{\textbf{Exo}}
  & Ctrl-World
  & 23.75 & 0.845 & 0.081 & 22.94 & 203.6
  & 21.37 & 0.828 & 0.097 & \underline{26.77} & 234.6
  & 19.77 & 0.734 & 0.124 & 38.49 & 600.9 \\

  & Na\"{\i}ve Mix \textbf{(Ours)}
  & \underline{24.71} & \underline{0.859} & \underline{0.073} & \underline{21.92} & \underline{195.2}
  & \textbf{22.46} & \textbf{0.840} & \textbf{0.085} & 27.19 & \underline{234.4}
  & \textbf{21.08} & \textbf{0.760} & \textbf{0.100} & \textbf{33.67} & \textbf{338.2} \\

  & LoRA w/ DCL \textbf{(Ours)}
  & \textbf{24.84} & \textbf{0.861} & \textbf{0.071} & \textbf{21.88} & \textbf{190.6}
  & \underline{22.37} & \underline{0.839} & \underline{0.087} & \textbf{26.03} & \textbf{210.1}
  & \underline{20.55} & \underline{0.751} & \underline{0.107} & \underline{34.65} & \underline{391.5} \\

  \midrule

  \multirow{4}{*}{\textbf{Wrist}}
  & Ctrl-World
  & 18.90 & 0.696 & 0.277 & 30.48 & 324.4
  & \underline{17.93} & 0.714 & 0.264 & \underline{19.37} & 162.4
  & 19.03 & 0.642 & 0.309 & 22.09 & \underline{220.8} \\

  & WEAVER
  & 17.50 & 0.640 & 0.332 & 41.88 & 561.9
  & 17.23 & 0.682 & 0.296 & 25.20 & 222.9
  & 18.42 & 0.583 & 0.361 & 50.12 & 478.5  \\

  & Na\"{\i}ve Mix \textbf{(Ours)}
  & \underline{19.56} & \underline{0.713} & \underline{0.252} & \underline{29.47} & \underline{324.1}
  & \underline{17.93} & \underline{0.717} & \underline{0.256} & 19.67 & \underline{157.6}
  & \textbf{20.30} & \textbf{0.674} & \textbf{0.273} & \underline{20.20} & 223.9 \\

  & LoRA w/ DCL \textbf{(Ours)}
  & \textbf{19.60} & \textbf{0.713} & \textbf{0.247} & \textbf{29.24} & \textbf{310.3}
  & \textbf{18.16} & \textbf{0.722} & \textbf{0.253} & \textbf{18.71} & \textbf{150.5}
  & \underline{19.80} & \underline{0.662} & \underline{0.278} & \textbf{20.08} & \textbf{218.7} \\

  \bottomrule
  \end{tabular}%
  }
  \end{table*}

\begin{table*}[t]
\centering
\caption{Average scores across 3 evaluation datasets in WorldArena benchmark.
}
\label{tab:worldarena_overall}

\resizebox{\textwidth}{!}{
\begin{tabular}{l ccc ccc ccc}
\toprule
\multirow{3}{*}{\textbf{Model}}
& \multicolumn{3}{c}{\textbf{Visual Quality}}
& \multicolumn{3}{c}{\textbf{Motion Quality}}
& \multicolumn{3}{c}{\textbf{Content Consistency}} \\
\cmidrule(lr){2-4}
\cmidrule(lr){5-7}
\cmidrule(lr){8-10}
&
\shortstack{Image\\Quality}
& \shortstack{Aesthetic\\Quality}
& \shortstack{JEPA\\Similarity}
& \shortstack{Dynamic\\Degree}
& \shortstack{Flow\\Score}
& \shortstack{Motion\\Smoothness}
& \shortstack{Subject\\Consistency}
& \shortstack{Background\\Consistency}
& \shortstack{Photometric\\Consistency} \\
\midrule

Ctrl-World
& 47.0
& 36.8
& 83.4
& 36.3
& 33.4
& \underline{69.0}
& 68.4
& 70.7
& 39.2 \\

Na\"ive Mix (\textbf{Ours})
& \textbf{48.3}
& \underline{36.9}
& \underline{86.5}
& \textbf{38.8}
& \underline{33.8}
& 68.9
& \textbf{75.8}
& \textbf{78.2}
& \textbf{43.7} \\

LoRA w/ DCL (\textbf{Ours})
& \underline{48.1}
& \textbf{37.0}
& \textbf{89.0}
& \underline{38.5}
& \textbf{34.0}
& \textbf{69.7}
& \underline{74.3}
& \underline{76.8}
& \underline{41.6} \\

\bottomrule
\end{tabular}
}

\vspace{0.5em}

\resizebox{0.82\textwidth}{!}{
\begin{tabular}{l cc cc cc c}
\toprule

\multirow{3}{*}{\textbf{Model}}
& \multicolumn{2}{c}{\textbf{Physics Adherence}}
& \multicolumn{2}{c}{\textbf{3D Accuracy}}
& \multicolumn{2}{c}{\textbf{Controllability}}
& \multirow{3}{*}{\shortstack{\textbf{EWM}\\\textbf{Score}}} \\
\cmidrule(lr){2-3}
\cmidrule(lr){4-5}
\cmidrule(lr){6-7}
&
\shortstack{Interaction\\Quality}
& \shortstack{Trajectory\\Accuracy}
& \shortstack{Depth\\Accuracy}
& Perspectivity
& \shortstack{Instruction\\Following}
& \shortstack{Semantic\\Alignment}
& \\

\midrule

Ctrl-World
& 60.1
& 48.3
& 95.1
& 81.9
& 54.2
& 87.7
& 60.76 \\

Na\"ive Mix (\textbf{Ours})
& \textbf{62.1}
& \textbf{54.6}
& \textbf{95.4}
& \textbf{83.4}
& \underline{57.1}
& \textbf{87.8}
& \textbf{63.41} \\

LoRA w/ DCL (\textbf{Ours})
& \underline{61.9}
& \underline{53.0}
& \underline{95.1}
& \underline{83.0}
& \textbf{57.4}
& \underline{87.7}
& \underline{63.13} \\

\bottomrule
\end{tabular}
}
\end{table*}

\begin{wraptable}{r}{0.5\textwidth}
    \centering
    \footnotesize
    \setlength{\tabcolsep}{4pt}
    \caption{Human preference scores across three evaluation sets.}
    \label{tab:human_pref}
    \begin{tabular}{@{}lccc@{}}
        \toprule
        \textbf{Model}
        & \textbf{Eval Set 1~\cite{Guo2026}}
        & \textbf{Eval Set 2~\cite{Jain2026}}
        & \textbf{Ours} \\
        \midrule
        Ctrl-World
        & 989.9 & 985.6 & 872.5 \\
        Na\"ive Mix
        & \underline{1004.3}
        & \textbf{1017.2}
        & \textbf{1073.1} \\
        LoRA w/ DCL
        & \textbf{1005.7}
        & \underline{997.4}
        & \underline{1054.4} \\
        \bottomrule
    \end{tabular}
\end{wraptable}

\mypara{Human Preference.}
As shown in Table~\ref{tab:human_pref}, both co-trained variants achieve higher preference scores than Ctrl-World across three evaluation sets. The preference gains are modest on the Ctrl-World and WEAVER evaluation sets but noticeably larger on our evaluation set. Ctrl-World obtains a preference score of 872.5, compared with 1073.1 for Na\"ive Mix and 1054.4 for LoRA with DCL. Thus, human preferences consistently favor sim-and-real co-training, with the largest gains observed on trajectories containing interactions and camera viewpoints underrepresented in real-world demonstrations.

\subsection{Policy Evaluation with World Model}
\label{sec:policy_eval}

To evaluate whether \ours{} can reliably estimate policy performance, we compare policy success rates in the learned world models with those measured on the physical robot.

\mypara{Policies and Tasks.}
We evaluate three generalist VLA policies: $\pi_0\text{-DROID}$~\cite{Black2025Pi0}, $\pi_0\text{-FAST-DROID}$~\cite{Pertsch2025FAST}, and $\pi_{0.5}\text{-DROID}$~\cite{black2025pi05} from the $\pi$ series of models, trained on large-scale real data and then post-trained on DROID~\cite{Khazatsky2024}. We consider three manipulation tasks: \emph{PnP Banana}, which requires placing a banana on a plate while ignoring a similarly colored distractor; \emph{PnP Block}, which requires placing a green block on a plate while ignoring blocks of other colors; and \emph{Fold Towel}, which requires folding a towel in half.

\mypara{Evaluation Protocol.}
We evaluate with two different exocentric camera viewpoints to test robustness to camera viewpoints. For each task, we fix 10 initial configurations of the task objects and evaluate on each configuration twice, one for each exocentric camera viewpoint, totaling to 20 trials per policy per task. All policies operate at a nominal frequency of 15\,Hz with an action chunk length of 15. A rollout is terminated upon task success, if the robot triggers safety stops or performs dangerous movements, or after 682 steps. Given the videos from all 3 cameras (left, right, wrist) from the real-world rollouts, we take the first frame from each camera along with the corresponding proprioceptive observation and use them to initialize matched policy rollouts in both \ours{} and Ctrl-World. We manually annotate task success for both real-world and generated rollouts. We measure agreement between predicted and real-world success rates using Pearson's $r$, Spearman's $\rho$, and mean maximum rank violation (MMRV)~\cite{li24simpler} across the nine policy--task pairs.

\begin{wrapfigure}{r}{0.6\textwidth}
    \centering
    \includegraphics[width=\linewidth]{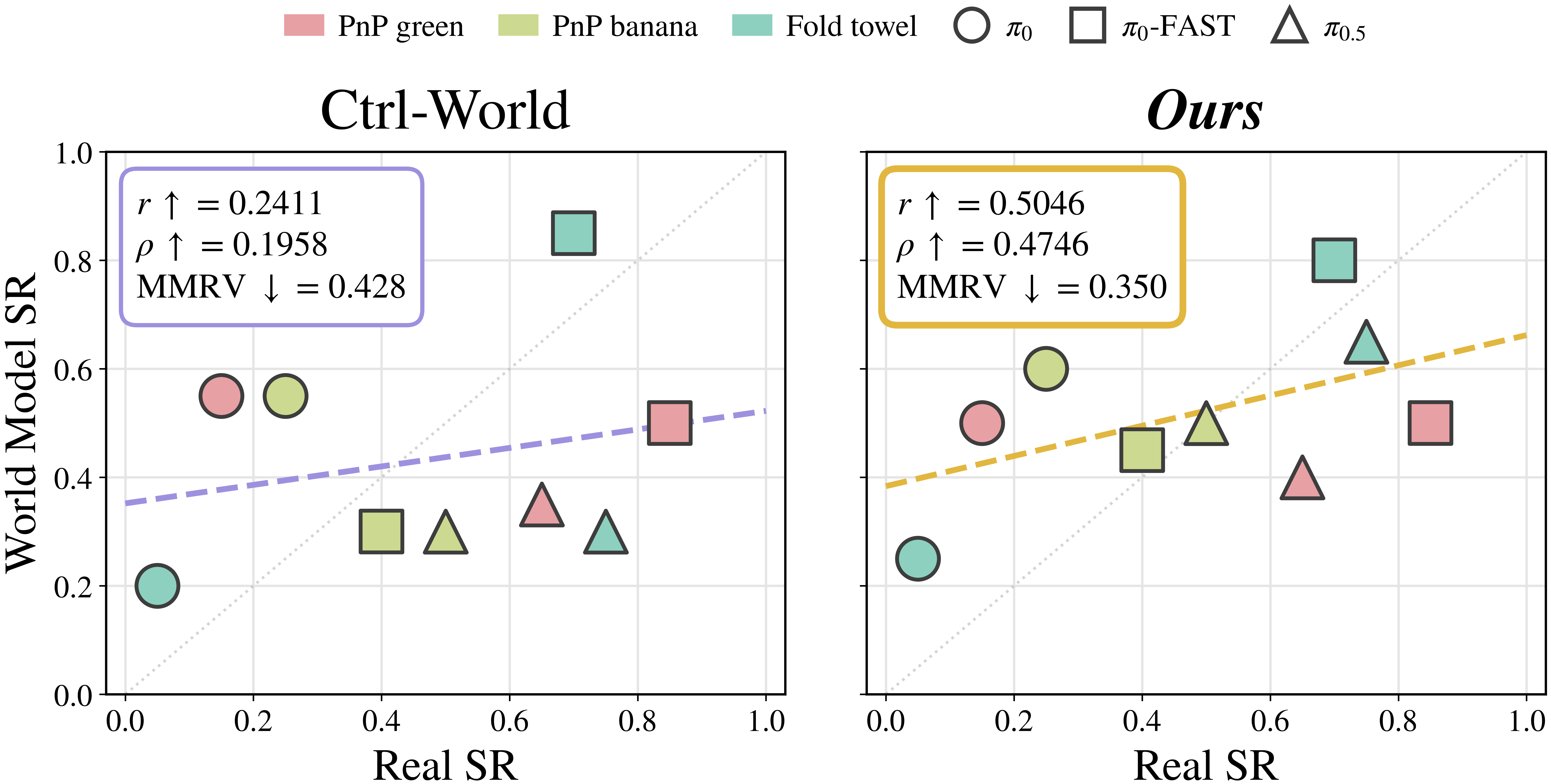}
    \caption{\textbf{Policy evaluation.} World-model versus real-robot success rates across three policies and three tasks. Insets report Pearson's $r$ ($\uparrow$), Spearman's $\rho$ ($\uparrow$), and mean maximum rank violation (MMRV $\downarrow$)~\cite{li24simpler}.}
        \label{fig:policy_eval}
\end{wrapfigure}

\mypara{Results.} 
As shown in Fig.~\ref{fig:policy_eval}, policy evaluations in \ours{} have stronger rank-order correlation and consistency with real-world evaluations, compared to Ctrl-World. \ours{} and real-world evaluations are correlated with Pearson's $r=0.50$, Spearman's $\rho=0.47$, and $\text{MMRV}=0.35$. These results indicate stronger agreement with real-world evaluations than Ctrl-World, which is correlated with the real world at Pearson's $r=0.24$, Spearman's $\rho=0.20$, and $\text{MMRV}=0.43$. Evidently, mixing in synthetic data provides myriad counterfactuals and diverse actions, allowing for a greater faithfulness in policy outcomes to the real world. Interestingly, despite mixing in synthetic data that focuses on rigid-body interaction, the \textit{Fold Towel} task is highly correlated between \ours{} and the real world, indicating that synthetic data is not deleterious to a wider variety of tasks than simply pick and place.

\subsection{Test-Time Search with World Model}
\label{sec:test-time-search}

\mypara{Best-of-N Selection.}
We combine a stochastic policy, an action-conditioned world model, and a reward model for test-time search via \emph{Best-of-N} selection~\cite{lightman2024verify, Zhang2026VERITAS}. At each decision step, we sample $N=4$ candidate action chunks from $\pi_{0.5}\text{-DROID}$~\cite{black2025pi05}, each chunk consisting of 15 action steps. We roll out each candidate in the world model and use Robometer~\cite{Liang2026Robometer} to rank the predicted future frames. The robot executes the first 12 action steps of the highest-scoring candidate and then repeats the selection procedure.

\begin{figure}[t]
    \centering
    \includegraphics[width=0.9\linewidth]{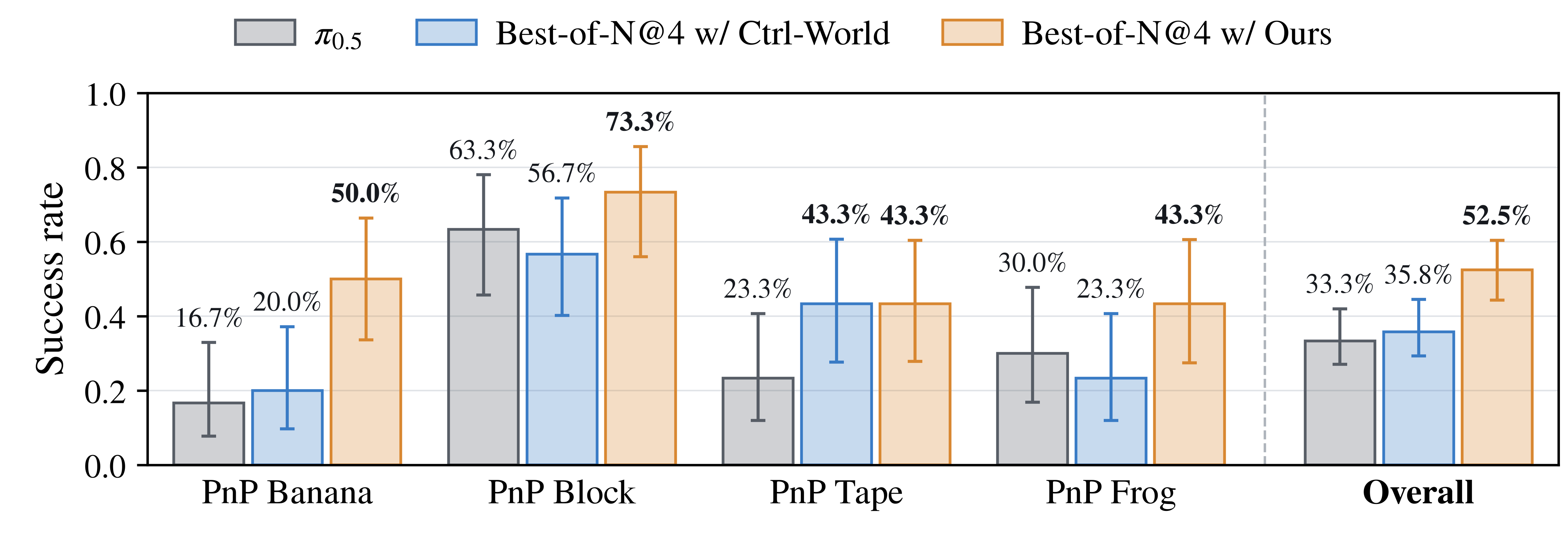}
    \caption{\textbf{Test-time search with Best-of-N selection.} Real-world manipulation success rates of the base policy $\pi_{0.5}\text{-DROID}$ and Best-of-N search ($N=4$) with Ctrl-World and \ours{} across four tasks. Each method is evaluated over 30 trials per task. Error bars denote 95\% credible intervals.}
    \label{fig:best-of-n-result}
\end{figure}

\begin{figure*}[t]
    \centering
    \includegraphics[width=\linewidth]{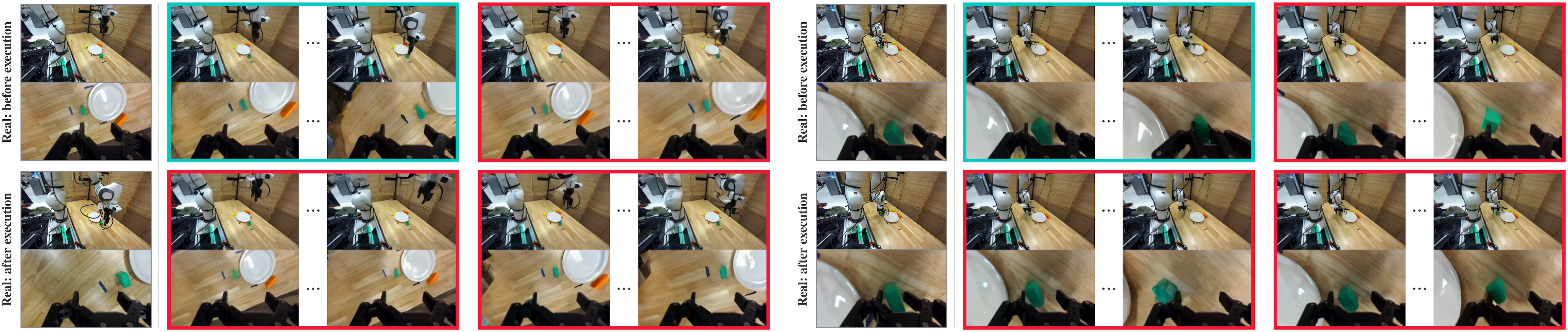}
    \caption{\textbf{Test-time search examples.} We show examples during approach (left) and grasp (right), for placing a green block on a plate. Each example includes real observations before and after executing the selected action chunk, alongside four candidate world-model rollouts. Green borders denote selected candidates and red borders denote non-selected candidates.}
    \label{fig:best-of-n-pair}
\end{figure*}


\mypara{Evaluation Protocol.}
We evaluate the base policy and test-time search with Ctrl-World and \ours{} on four real-world manipulation tasks: \emph{PnP Banana}, \emph{PnP Block}, \emph{PnP Tape}, and \emph{PnP Frog}. The policy takes one exocentric view and one wrist-camera view as input, while the world model conditions on and predicts two exocentric views and one wrist-camera view. For each trial, Robometer scores the predicted trajectory from the same exocentric viewpoint used by the policy. We conduct 15 trials per exocentric viewpoint, totaling 30 trials per task and 120 trials per method. We evaluate the base policy and Best-of-N selection with two world models under the same experimental conditions and manually annotate task success for real-world rollouts.


\mypara{Results.}
As shown in Fig.~\ref{fig:best-of-n-result}, test-time search with \ours{} achieves an overall success rate of 52.5\% (63/120), compared with 33.3\% (40/120) for the base policy and 35.8\% (43/120) for search with Ctrl-World. These correspond to improvements of 19.2 percentage points and 16.7 percentage points, respectively. At the task level, search with \ours{} improves over the base policy on all four tasks and matches or outperforms search with Ctrl-World. The largest improvement occurs on \emph{PnP Banana}, where success increases from 16.7\% for the base policy and 20.0\% for Ctrl-World to 50.0\% for \ours{}. The aggregate results demonstrate the benefit of sim-and-real co-training for test-time search. We visualize two examples during test-time search in Fig.~\ref{fig:best-of-n-pair}.

\subsection{Disentangling Simulation Data from Additional Training}
\label{sec:droid-only}

To determine whether the observed improvements stem from simulation data or additional training on real-robot data, we fine-tune Ctrl-World exclusively on DROID and compare it against Na\"ive Mix and LoRA with DCL. Since Ctrl-World is pretrained on DROID, continued fine-tuning on the same dataset provides a baseline for assessing the benefits of additional optimization without simulation data. All three methods are fine-tuned from Ctrl-World for 70k steps. 

\begin{figure}[t]
  \centering
  \includegraphics{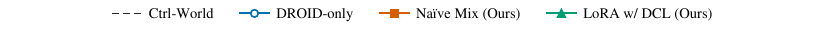}\\[-1pt]
  \begin{subfigure}[b]{0.369\linewidth}
    \includegraphics[width=\linewidth]{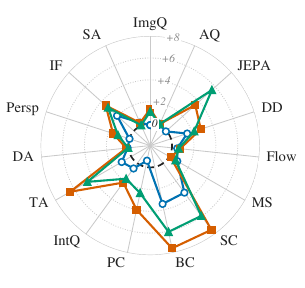}
    \caption{Per metric}\label{fig:wa_metrics}
  \end{subfigure}%
  \begin{subfigure}[b]{0.396\linewidth}
    \includegraphics[width=\linewidth]{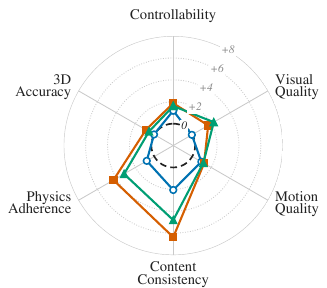}
    \caption{Per dimension}\label{fig:wa_dimensions}
  \end{subfigure}%
  \begin{subfigure}[b]{0.235\linewidth}
    \includegraphics[width=\linewidth]{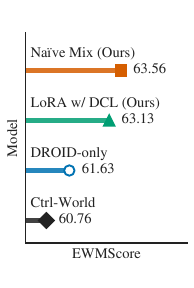}
    \caption{Overall EWMScore}\label{fig:wa_ranking}
  \end{subfigure}
  \caption{\textbf{Sim-and-real co-training outperforms real-only fine-tuning on WorldArena.} All three methods are fine-tuned from Ctrl-World for 70k optimization steps. Scores are averaged across three evaluation sets. (a, b) Improvements over Ctrl-World (dashed line) across 15 metrics and six dimensions, respectively. Each dimension averages its constituent metrics: \emph{Visual Quality}---image quality (ImgQ), aesthetic quality (AQ), and JEPA similarity (JEPA); \emph{Motion Quality}---dynamic degree (DD), flow score (Flow), and motion smoothness (MS); \emph{Content Consistency}---subject consistency (SC), background consistency (BC), and photometric consistency (PC); \emph{Physics Adherence}---interaction quality (IntQ) and trajectory accuracy (TA); \emph{3D Accuracy}---depth accuracy (DA) and perspectivity (Persp); \emph{Controllability}---instruction following (IF) and semantic alignment (SA). (c) Overall EWMScore, averaged across all 15 metrics.}
  \label{fig:worldarena_70k}
  \end{figure}

As shown in Fig.~\ref{fig:wa_ranking}, continued fine-tuning on DROID improves EWMScore from 60.76 to 61.63. Both co-training methods yield larger improvements, with Na\"ive Mix and LoRA with DCL achieving 63.56 and 63.13, respectively. These results suggest that additional optimization alone cannot fully account for the improvements observed with sim-and-real co-training.

We further examine how large-scale simulation data affects individual aspects of video prediction in Fig.~\ref{fig:wa_metrics} and Fig.~\ref{fig:wa_dimensions}. Both co-training methods outperform DROID-only across all six WorldArena dimensions, with the largest gains in content consistency and physics adherence. In particular, Na\"ive Mix and LoRA with DCL improve trajectory accuracy over DROID-only by 5.44 and 3.63 points, respectively, while improvements in motion quality and 3D accuracy are comparatively modest. These findings support our hypothesis that large-scale simulation data provides complementary supervision for learning how robot actions affect physical dynamics in the real world.

\section{Discussion}
\label{sec:discussion}

We present \ours{}, a family of action-conditioned world models co-trained on real-robot and large-scale simulation data. Our results show that sim-and-real co-training improves real-world video prediction, particularly for off-nominal interactions and underrepresented camera viewpoints. These improvements are also reflected in human preferences. Beyond video prediction, \ours{} achieves stronger agreement with real-world policy evaluations and improves real-robot task success through test-time search.

Our study has several limitations. First, the simulation data primarily cover rigid-object pick-and-place interactions. Whether these benefits extend to more diverse manipulation tasks involving deformable objects and complex contact dynamics remains an open question. Second, we explore a limited range of simulation-to-real data ratios. Further investigation is needed to understand how the optimal mixture varies with the scale and diversity of both data sources. Finally, future work could investigate how to systematically generate counterfactual interactions in simulation to broaden the coverage of state-action transitions for training robotic world models.

\section*{Acknowledgments}

This research was supported in part by Toyota Research Institute (TRI) and Microsoft Research. The opinions and conclusions expressed in this article are solely those of the authors and do not necessarily reflect those of TRI or any other Toyota entity. We gratefully acknowledge computational support from the Google TPU Research Cloud (TRC) Program, NVIDIA Academic Grant Program, and Gemini Academic Program, as well as the computing and storage resources provided through the Della cluster by Princeton Research Computing. The authors would like to thank Mingtong Zhang and Yanbo Xu for helpful discussions and Tenny Yin for providing invaluable feedback on the manuscript.     

\clearpage
\bibliographystyle{unsrt}
\bibliography{references.bib}

\clearpage

\end{document}